%% file: main.tex
\ifdefined\XeTeXversion
  \RequirePackage[OT1]{fontenc}
\fi
\documentclass[conference]{IEEEtran}
\usepackage{times}
\usepackage[numbers,sort]{natbib}
\usepackage{multicol}
\usepackage{amsmath,amssymb}
\usepackage{graphicx}
\usepackage{xcolor}
\colorlet{figthreered}{black}

\usepackage[bookmarks=true,hidelinks]{hyperref}

\hypersetup{
  pdftitle={FEEL: Embodied Energetic Perception in Unstructured Flows via Expectation Mismatch},
  pdfauthor={},
  pdfsubject={Torque-based work prediction and pitching-phase action selection},
  pdfkeywords={proprioception, hydrodynamic interaction, torque, mechanical work},
  pdfcreator={},
  pdfproducer={}
}
\begin{document}
\title{FEEL: Embodied Energetic Perception in Unstructured Flows via Expectation Mismatch}
\author{Linhao Jin, Zihan Zhang, Qimin Feng, and Qiang Zhong}
% Add the assigned Paper-ID only after OpenReview provides it.
\maketitle
\thispagestyle{empty}

\input{sections/00_abstract}
\IEEEpeerreviewmaketitle
\input{sections/01_introduction}

\input{sections/01_related_work}
\input{sections/02_problem_formulation}
\input{sections/03_proprioceptive_model}
\input{sections/04_experiments}
\input{sections/05_results}

\input{sections/05_findings_limitations}
\clearpage
% Reset column height after draining double-column floats. The older official
% class otherwise carries a reduced column room into the bibliography.
\twocolumn
% The current CFP prohibits external links in the review copy. Keep DOI text
% for traceability without URL fields or linked paper titles in the bibliography.
\providecommand{\doi}[1]{doi: #1}
\bibliographystyle{plainnat}
\bibliography{references}
\end{document}

%% file: sections/00_abstract.tex
\begin{abstract}
Swimming robots encounter changing flows that can increase or reduce the cost of motion. We hypothesize that the robot's own nominal dynamics provide a common energetic reference across flow structures. We present FEEL, a self-model-based sensing framework that compares measured motor torque with the torque expected for the same motion in undisturbed flow. The nominal reference is learned from solo motion, and multiplying the torque residual by angular velocity estimates incremental mechanical power. This interprets fluid interactions through their energetic consequences without reconstructing or classifying the flow. Paired simulations across four disturbance types demonstrate load-change detection and show that residual histories improve motion tuning over raw-torque feedback. In water-tunnel in-line schooling pitching propulsor experiments, the simulation-trained controller was deployed zero-shot with real-time solo calibration of the torque reference. Across 43 paired decisions covering four upstream motion programs and two pitching frequencies, FEEL successfully identified all interaction cases and reduced mean positive motor work by 4.7--9.9\% across the eight conditions in the first complete cycle after adjustment, relative to holding the current timing.
\end{abstract}

%% file: sections/01_introduction.tex
\section{Introduction}
\label{sec:intro}

When robots swim in oceans and rivers, they encounter changing flows that can increase or reduce the cost of locomotion~\cite{liao2007review}. Fish exploit vortices behind obstacles and coordinate their movements with neighboring swimmers' wakes~\cite{liao2003fish,li2020vortex}, while schooling can reduce locomotion costs even in turbulent flows~\cite{zhang2024turbulent}. Biological flow sensing has inspired artificial lateral lines and whisker-like sensors for flow characterization and wake detection~\cite{yang2006distant,beem2015whisker}. Learning-based approaches have further enabled energy-saving behaviors from sensory feedback under selected flow conditions~\cite{verma2018efficient,li2021fish}. Yet changes in Reynolds number alone can alter wake structure and reduce the performance of learned policies~\cite{jiao2025sensing}. The complex flow combinations encountered in natural waters make case-by-case training impractical and call for an alternative sensing approach that retains its physical meaning across changing flows.

\suppressfloats[t]
\begin{figure}[t]
\centering
\includegraphics[width=\columnwidth]{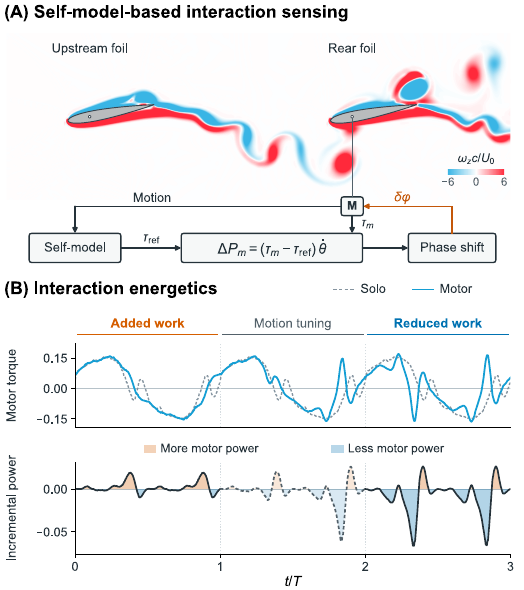}
\caption{\textbf{FEEL uses motor torque to adjust stroke timing.}
(A) Comparing measured torque with the single-foil prediction $\tau_{\mathrm{ref}}$ reveals when the flow raises ($\Delta P_m>0$) or lowers ($\Delta P_m<0$) the motor power required for the same motion.
(B) Pre- and post-adjustment traces come from separate fixed-phase cases, each paired with matched single-foil data. The transition is schematic.}
\label{fig:setup}
\end{figure}

The robot's own nominal dynamics provide a common reference for sensing these energetic effects. Human motor control similarly uses internal models to predict movement-dependent sensory feedback and loading~\cite{wolpert1995internal,flanagan1997internal}. This offers an intuitive analogy: a familiar movement can feel unexpectedly easier or harder when the environment assists or resists it. We introduce \emph{FEEL}, a self-model-based energetic sensing framework. A model identified from solo swimming predicts the torque expected for the current motion in undisturbed flow. Multiplying the difference between measured and predicted torque by the corresponding angular velocity estimates the instantaneous change in mechanical power. Different disturbances are thus expressed as increases or decreases in the instantaneous power required for the same motion, without need of reconstructing or classifying the flow.

We use FEEL to guide motion tuning that reduces motor work by exploiting unknown wakes. Paired simulations across four disturbance types provide matched-motion references for evaluating the sensed power changes. We then close the loop in simulation and experiments with a motor-driven pitching propulsor, using residual histories to select stroke-timing adjustments. In 43 paired hardware decisions at $0.24\,\mathrm{m/s}$, FEEL reduced positive motor work in the first complete cycle after adjustment relative to holding the current timing, with mean savings ranging from 4.7\% to 9.9\% across the eight operating conditions.

Our contributions are:
\begin{enumerate}
    \item A self-model-based framework for sensing hydrodynamic interactions relative to the robot's nominal motor loading.
    \item A common energetic interpretation of interaction residuals, validated against matched-motion references across disturbance types, with quantified sensitivity to self-model error.
    \item Closed-loop motion tuning in simulation and zero-shot hardware validation showing how sensed interactions can reduce positive motor work.
\end{enumerate}

\begin{figure*}[!t]
\centering
\includegraphics[width=\textwidth]{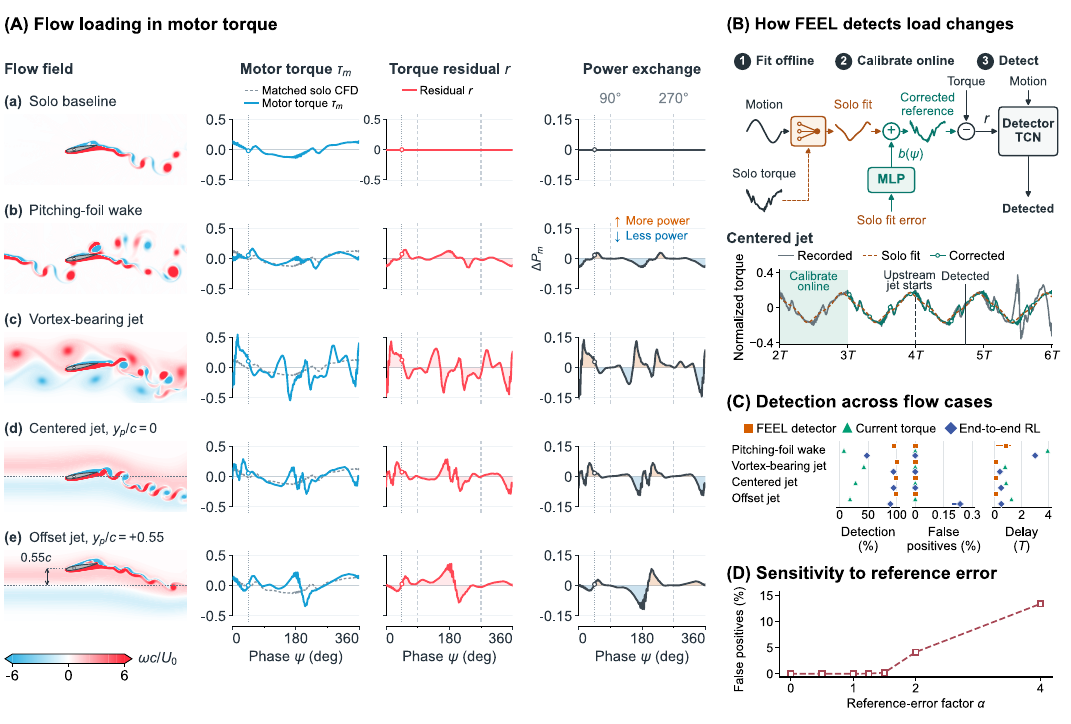}
\input{figures/fig2_refined_20261128/CAPTION_restructured}
\label{fig:physics}
\end{figure*}

%% file: figures/fig2_refined_20261128/CAPTION_restructured.tex
\renewcommand{\figurename}{\bfseries Fig.}%
\caption{Detecting flow-induced load changes from motor torque.
(A) Matched-motion simulations of the rear foil in a solo baseline and four disturbance types.
The torque residual $r$ changes motor power by $\Delta P_m = r\,\dot{\theta}$; circles mark the snapshot phase, and dashed lines mark pitch reversals.
(B) In the centered jet, FEEL detects a load change at $4.73T$ using torque residuals and pitch kinematics.
(C) Detection rate, false-positive rate, and delay across flow cases (mean and range over three realizations).
(D) False-positive rate as the reference error is scaled by $\alpha$ ($\alpha = 1$: calibrated reference).
Torque and power are normalized by $\tfrac12\rho U_0^2 c^2$ and $\tfrac12\rho U_0^3 c$ per unit span.}

%% file: sections/01_related_work.tex
\section{Related Work}
\label{sec:related-work}

\textit{Sensing flow with and through the body.} Robots sense flow through dedicated pressure arrays~\cite{salumae2013flow} or through the body's own mechanical response, using local force feedback to organize swimming~\cite{thandiackal2021emergence} or flapper force and torque to detect a nearby wall~\cite{panta2024touchless}. These methods use hydrodynamic loads to infer the environment or to drive movement. FEEL estimates how the flow changes the power required for the robot's current motion, providing energetic and temporal cues for adaptation.

\textit{Learning to exploit flows.} Reinforcement learning has produced energy-saving schooling~\cite{verma2018efficient} and proprioceptive gait adaptation~\cite{li2021fish}. Transferring these behaviors to unfamiliar flows relies on policy generalization. FEEL addresses robustness through its sensing architecture: the same nominal self-model provides a loading reference across flow types, preserving the energetic interpretation of interaction residuals as flow structure changes, without reconstructing or classifying the flow.

\textit{Self-models and interaction residuals.} Deviations from an internal model reveal external interactions: torque residuals detect and identify collisions~\cite{haddadin2017robot}, and shape-expectation mismatch lets soft robots separate self-motion from contact~\cite{wang2024sensing}. In robotic fish, an adaptive acceleration residual improves motion prediction under unknown background flow~\cite{chao2025flowadaptive}. During swimming, external interactions are superimposed on the substantial, recurring load generated by the robot's own motion. FEEL combines torque residuals with angular velocity to quantify the energetic effects of fluid interaction, revealing opportunities to reduce motor work that the robot can exploit through motion tuning.

%% file: sections/02_problem_formulation.tex
\section{Method}
\label{sec:method}
\label{sec:problem}

\subsection{Detecting Changes in Motor Load}
\label{sec:residual}
For a rear foil pitching in undisturbed flow, we model motor torque as $\tau_{\mathrm{ref}}=g(\theta,\dot\theta,\ddot\theta)+b(\psi)$ (Fig.~\ref{fig:setup}). We fit the ridge regression $g$ to solo runs. Over one calibration cycle, a small multilayer perceptron $b$ learns the remaining error as a function of pitch phase $\psi$ and is then held fixed. Measured torque $\tau_m$ gives the load residual and incremental motor power,
\begin{equation}
r=\tau_m-\tau_{\mathrm{ref}},\qquad \Delta P_m=r\dot\theta.
\label{eq:residual}
\end{equation}
The sign of $\Delta P_m$ indicates where in the stroke the flow raises or lowers drive power (Fig.~\ref{fig:physics}A). FEEL uses a causal temporal convolutional network (TCN) ensemble to score one pitching cycle $T$ of torque residuals and pitch kinematics (Fig.~\ref{fig:physics}B). An alarm at $t_k$ requires $0.05T$ above a threshold calibrated on solo development runs.

\subsection{Selecting the Next Phase Shift}
\label{sec:cost}
\label{sec:online}
At the alarm $t_k$, a second TCN scores candidate phase shifts $\delta\phi\in\Phi$ from the preceding $0.5T$ of $(r,\psi,\dot\theta)$ (Fig.~\ref{fig:reference}A). Positive shifts advance the stroke, negative shifts delay it, and zero preserves the current phase (Hold). We score positive motor work over the first full cycle $\mathcal I$ after a $0.75T$ quintic transition,
\begin{equation}
W_m^+(\delta\phi)=\int_{\mathcal I}\max\!\left(\tau_m(t;\delta\phi)\,\dot\theta(t;\delta\phi),0\right)\,dt.
\label{eq:work}
\end{equation}
For training, each shift and Hold branch from the same simulated flow state. The target for shift $i$ is the log work ratio $y_i=\log[W_m^+(\delta\phi_i)/W_m^+(0)]$. With prediction error $e_i=\hat y_i-y_i$, we minimize $\sum_i e_i^2+\lambda\sum_i(e_{i+1}-e_i)^2$, where adjacent indices denote neighboring shifts. The second term penalizes errors in the log work difference between neighboring shifts.

Let $j=\arg\min_i \hat y_i$. FEEL commands the selected shift only when its predicted saving exceeds $0.5\%$,
\begin{equation}
\delta\phi^*=\begin{cases}\delta\phi_j, & \hat y_j<\log(0.995),\\0, & \text{otherwise}.\end{cases}
\label{eq:rule}
\end{equation}
On hardware, the simulation-trained controller uses a calibrated solo reference and a $\pm180^\circ$ phase grid (Sec.~\ref{sec:setup-online}).

%% file: sections/03_proprioceptive_model.tex
% The detector and cost model are presented together in 02_problem_formulation.tex.

%% file: sections/04_experiments.tex
\section{Experimental Setup}

\subsection{Detecting Flow-Induced Load Changes}

In two-dimensional WaterLily simulations~\citep{weymouth2025waterlily}, we pair each disturbed run with an undisturbed single-foil run that follows the same rear-foil motion. We test a pitching-foil wake, a vortex-bearing jet, a centered jet, and an offset jet (Fig.~\ref{fig:physics}A). The torque difference between the paired clean runs gives a reference for the load induced by the disturbance. We label load onset when the root-mean-square torque difference over a quarter cycle first reaches 0.02 in normalized units.

Each flow type contributes one held-out condition with one clean and two perturbed realizations, for 12 test encounters. We calibrate the single-foil torque reference over $[2T,3T)$ and set the alarm threshold on separate solo development runs. We compare FEEL, an instantaneous-torque baseline, and an end-to-end reinforcement learning (RL) policy using the fraction of encounters detected, the delay from labeled onset to alarm, and the fraction of samples flagged within labeled disturbance intervals. We measure false positives on matched solo runs after $2T$ and repeat the measurement after scaling up the remaining reference error (Fig.~\ref{fig:physics}D).

\subsection{Comparing Phase Shifts from the Same Flow State}

\begin{figure}[!t]
\centering
\includegraphics[width=\columnwidth]{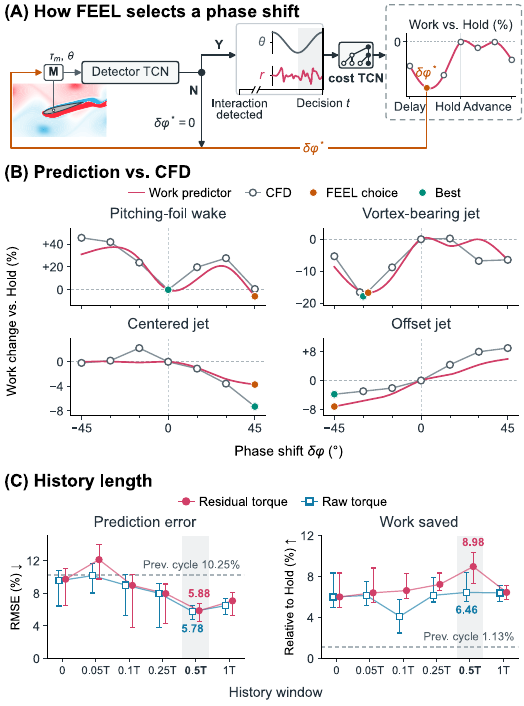}
\renewcommand{\figurename}{\bfseries Fig.}%
\caption{Phase selection from torque history. (A) At the alarm, FEEL scores shifts using half a cycle of torque residual and pitch kinematics. (B) Orange marks FEEL's choice and green the CFD minimum among seven tested shifts ($-45^\circ$ to $+45^\circ$). (C) At $0.5T$ (shaded), prediction errors are similar, yet shifts selected from residual and raw torque save 8.98\% and 6.46\% of positive work relative to Hold, respectively. Error bars span estimates obtained by omitting each flow type in turn.}
\label{fig:reference}
\end{figure}

FEEL's candidate phase shifts span $-180^\circ$ to $+180^\circ$. The paired simulations in Fig.~\ref{fig:reference} evaluate a subset of seven shifts from $-45^\circ$ to $+45^\circ$ in $15^\circ$ increments, with $0^\circ$ holding the current phase (Hold). In each of the 12 held-out encounters, all seven actions branch from the same flow state at the decision time. For all seven branches, we measure positive motor work over the first full cycle after the $0.75T$ transition. This identifies the lowest-work action among the seven tested in each encounter.

We evaluate the raw- and residual-torque predictors by the root-mean-square error in predicted percentage work change across candidates and by the work their selected actions save relative to Hold. A further baseline selects an action using only the previous cycle's work. The two predictors use the same history length, chosen on separate development trajectories with all decisions from a trajectory kept in the same fold. We weight the four flow types equally when reporting test performance.

\begin{figure*}[!t]
\centering
\includegraphics[width=\textwidth]{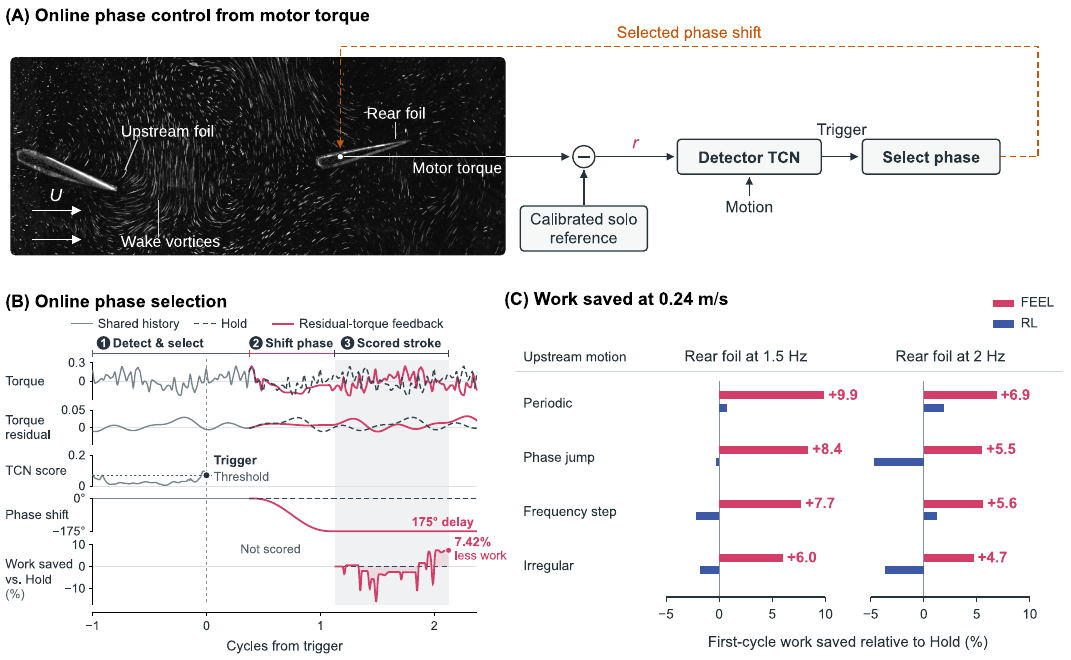}
\renewcommand{\figurename}{\bfseries Fig.}%
\caption{Closed-loop phase control in the water tunnel. (A) The photograph at left shows the upstream and rear foils. White specks are laser-illuminated tracer particles that reveal vortices shed by the upstream foil. At right, the controller selects a phase shift from rear-foil torque and pitch. (B) Under periodic upstream pitching, FEEL selects a $175^\circ$ phase delay and executes the transition over $0.75T$. The bottom trace shows cumulative positive motor work saved relative to Hold during the first full cycle after the transition. By the end of that cycle, FEEL has used 7.42\% less positive work. (C) FEEL and RL select actions at the same alarm at $0.24\,\mathrm{m/s}$. Bars show the mean percentage reduction in positive work relative to Hold for each condition. Negative values indicate increased work.}
\label{fig:control}
\end{figure*}

\subsection{Closed-Loop Phase Control in the Water Tunnel}
\label{sec:setup-online}

At a fixed inflow speed of $0.24\,\mathrm{m/s}$ ($Re=4.27\times10^4$), we test four upstream motion programs at each of two rear-foil frequencies (1.5 and 2\,Hz). The programs comprise periodic pitching, a phase jump, a frequency step, and irregular pitching, giving eight conditions. FEEL and RL select their actions at the same alarm. Each tested action and its Hold control are run in separate trials matched for inflow speed, rear-foil frequency, upstream program, and trigger time.

\emph{Rig and measurements.} Two NACA0012 foils of chord $c=0.178\,\mathrm{m}$ are spaced $3c$ apart. The rear foil pitches about its quarter chord with all three translational degrees of freedom locked. A servo drives each foil through a 10:1 gearbox. An encoder measures rear-foil pitch and an inline ATI Mini40 six-axis transducer measures pitching moment, both at 10\,ms intervals. We calibrate the single-foil torque reference separately at each rear-foil frequency.

\emph{Action selection.} Each six-second trial starts with the rear foil at fixed phase. At the first alarm, FEEL uses the preceding half cycle of torque residual and pitch kinematics to select a shift from the full $-180^\circ$ to $+180^\circ$ range. RL uses the same duration of raw torque, pitch angle, and pitch rate. The instantaneous-torque baseline uses a single torque sample and the current motion. We train RL in simulation by fitted Q iteration~\citep{ernst2005fitted} to minimize cumulative positive work over three consecutive decisions, with the water-tunnel test speed held out during training.

\emph{Scoring and aggregation.} The 43 paired decisions comprise 20 at 1.5\,Hz and 23 at 2\,Hz. We score all policies on positive motor work in the first complete cycle after the transition (Eq.~\eqref{eq:work}). For each pair, we compute the percentage saving relative to Hold as $100(1-W_m^+/W_{\mathrm{Hold}}^+)$. We average these savings within each of the eight conditions and report differences between FEEL and RL in percentage points (Fig.~\ref{fig:control}C).

%% file: sections/05_results.tex
\section{Results}
\label{sec:results}

\subsection{Torque Residuals Reveal Changes in Hydrodynamic Loading}
\label{sec:res-detect}

Even when the rear foil followed the same pitching motion, the torque required to sustain that motion varied with the incoming flow. Subtracting the single-foil reference torque revealed how the additional load varied over the stroke (Fig.~\ref{fig:physics}A). Across four flow types, both the residual detector and the end-to-end reinforcement learning (RL) policy detected load changes in all 12 held-out encounters. Mean delay from labeled load onset to alarm was $0.25T$ for the residual detector and $1.09T$ for RL (Fig.~\ref{fig:physics}C). During labeled disturbance intervals, the residual detector flagged 98.1\% of samples, compared with 24.1\% for the instantaneous-torque baseline.

Detection was sensitive to the accuracy of the single-foil reference. The phase-dependent correction reduced the root-mean-square error (RMSE) of the reference torque from 0.032 to 0.006. With the corrected reference, no sample in any matched single-foil trial crossed the detection threshold. Doubling and quadrupling the remaining reference error raised the false-positive rate to 4.1\% and 13.4\%, respectively (Fig.~\ref{fig:physics}D).

\subsection{Half a Cycle of Load History Informs the Timing of the Next Stroke}
\label{sec:res-select}

The direction of the work-saving phase shift depended on the flow. In the vortex-bearing jet, a $30^\circ$ delay reduced positive motor work by 17.9\% relative to holding phase (Hold). In the centered jet, a $45^\circ$ advance saved 7.3\% (Fig.~\ref{fig:reference}B). To test whether the controller could choose among these actions from recent load history, we evaluated all seven candidate shifts from the same simulated flow state in each encounter. Using only the torque residual and pitching motion over the preceding half cycle, the controller selected the lowest-work shift in 9 of 12 held-out encounters. In the pitching-foil wake shown in Fig.~\ref{fig:reference}B, Hold was the lowest-work choice. The controller selected an advance that used 0.6\% more work.

Across the 12 encounters, the selected shifts reduced positive motor work in the first full cycle after the phase transition by 8.98\% relative to Hold. Choosing the best tested shift at each encounter would have saved 10.22\%, so the controller captured 88\% of the available saving. Subtracting the single-foil reference improved action selection even though prediction errors were similar. With the same half-cycle history, raw and residual torque predicted work changes across candidate shifts with RMSEs of 5.78 and 5.88 percentage points, respectively. Yet the shifts selected from raw torque saved only 6.46\% on average. Selecting a shift from the previous cycle's work alone saved 1.13\% (Fig.~\ref{fig:reference}C).

\subsection{Residual Feedback Reduces Positive Motor Work in Closed-Loop Water-Tunnel Experiments}
\label{sec:res-online}

In the periodic wake shown in Fig.~\ref{fig:control}B, FEEL selected a $175^\circ$ phase delay at the alarm using the preceding half cycle of torque residual and pitch kinematics. The phase transition took $0.75T$. In the first full cycle after the transition, the rear foil used 7.42\% less positive motor work than in the matched Hold trial.

Figure~\ref{fig:control}C summarizes 43 paired decisions at a fixed inflow speed of $0.24\,\mathrm{m/s}$. Across the four upstream motion programs, FEEL reduced mean first-cycle positive motor work relative to Hold by 6.0--9.9\% when the rear foil pitched at 1.5\,Hz and by 4.7--6.9\% when it pitched at 2\,Hz. At each rear-foil frequency, savings were greatest under periodic upstream pitching and smallest under irregular motion.

At the same trigger, the end-to-end RL policy saved work under periodic pitching at both frequencies and under a frequency step at 2\,Hz. In the other five conditions, it required more positive motor work than Hold on average. Under irregular upstream motion, FEEL saved 6.0\% at 1.5\,Hz and 4.7\% at 2\,Hz, while RL required more work than Hold at both frequencies. FEEL's mean savings exceeded RL's in every condition. The advantage ranged from approximately 4.4 percentage points for a frequency step at 2\,Hz to 10.2 points for a phase jump at 2\,Hz.

%% file: sections/05_findings_limitations.tex
\section{Discussion, Limitations, and Future Work}
\label{sec:discussion}

FEEL establishes a common energetic reference for interpreting fluid interactions through the robot's own motion. The energetic effect of a load depends on both its magnitude and its timing: for a torque residual of fixed sign, $\Delta P_m=r\dot{\theta}$ reverses sign when the pitching direction reverses. A disturbance can therefore assist one part of a stroke and oppose another. The different adjustments selected in the vortex-bearing and centered jets illustrate how this shared interpretation supports distinct responses without identifying the flow type. Residual and raw torque gave similar work-prediction errors, yet the residual led to lower-work choices. Detection reliability also depended on the accuracy of the solo calibration.

We will compare interaction detection and control performance across FEEL, learning-based controllers, and model-based controllers using the same sensors, actions, and evaluation horizons. A systematic sweep over $Re=2\times10^3$--$2\times10^4$ will complement the current experiments at higher Reynolds numbers and test how changes in flow structure affect the energetic representation and its use in motion tuning. We will also extend tuning beyond phase to stroke amplitude and position within the wake. An offset jet, for example, offers a choice between changing the stroke and moving to a different part of the flow to access favorable interactions. These extensions would allow sensed loading to guide both how and where the robot moves. To assess their value for sustained propulsion, we will compare cumulative positive motor work under matched propulsive requirements, accounting for the work expended during transitions and repositioning as well as subsequent strokes.